\documentclass[lettersize,journal]{IEEEtran}

\usepackage[utf8]{inputenc}
\usepackage{amsmath}
\usepackage{mathtools}
\usepackage{amssymb,amsfonts}
\usepackage{array}
\usepackage{graphicx}
\graphicspath{{./figures/}{../figures/}}
\usepackage{booktabs}
\usepackage{cite}
\usepackage{algorithm}
\usepackage{algorithmic}
\usepackage{multirow}
\usepackage{bm}
\usepackage{xcolor}
\usepackage{hyperref}
\usepackage{makecell}
\usepackage{caption}

\newcommand{\methodname}{\textsc{IERA}}
\newcommand{\atse}{\textsc{ATSE}}
\newcommand{\lcse}{\textsc{LCSE}}
\newcommand{\lair}{\textsc{LAR}}

\begin{document}
	
	\title{Interactive Evidence Resolution for Multimodal Sentiment Analysis}
	
	\author{
		Xiaohua~Huang,
		Bingrui~Lei,
		Xiuyan~Shao,
		Xiaopeng~Hong,
		Yuan~Zong,
		Ling~Zhou,
		Wenming~Zheng
		
		\thanks{Xiaohua Huang and Bingrui Lei are with the School  of Communication and Information Engineering, School of Integrated Circuits, Nanjing Institute of Technology, Nanjing 210096, China (e-mail:  xiaohuahwang@gmail.com; bingruilei00@gmail.com).}
		
		\thanks{Xiuyan Shao is with the School of Economics and Management, Southeast University, Nanjing 211196, China (e-mail:  xiuyan\_shao@seu.edu.cn).}
		
		\thanks{Xiaopeng Hong is School of Computer Science and Technology, Harbin Institute of Technology, Harbin 150006, China  (email: hongxiaopeng@hit.edu.cn).}
		
		\thanks{Ling Zhou is with the School of Computer Science and Engineering, Macau University of Science and Technology, Macau SAR, 999078, China (e-mail: lzhou@must.edu.mo).}
		
		\thanks{Yuan Zong and Wenming Zheng is with the Key Laboratory of Child Development and Learning Science (Southeast University), Ministry of Education, Nanjing 210096, China, and also with the School of Biological Science and Medical Engineering, Southeast University, Nanjing 210096, China (e-mail: xhzongyuan@seu.edu.cn, wenming\_zheng@seu.edu.cn).}

	}
	
	\markboth{}%
	{}
	
	\maketitle
	
	\begin{abstract}
Multimodal sentiment analysis (MSA) predicts utterance-level sentiment from language, acoustic prosody, and visual behavior. Nonverbal cues are observable but context-dependent, as the same cue can signal agreement, sarcasm, or politeness depending on its temporal unfolding and co-occurring speech. We formulate MSA as an evidence resolution problem that requires deciding when a nonverbal cue becomes sentiment-relevant evidence and how to interpret it in linguistic context. We propose Interactive Evidence Resolution Architecture, namely, IERA, which organizes this resolution into three ordered stages. First, Adaptive Temporal Support Encoding learns acoustic and visual representations across multiple temporal scales. Second,  Language-Conditioned Selective Evolution updates nonverbal representations via text-conditioned state evolution, yielding interpreted acoustic-language and visual-language evidence. Finally, Language-anchored routing keeps text as an always-active semantic anchor while routing only complementary nonverbal evidence. Experiments on three MSA benchmarks show IERA outperforms  strong fusion, state-space, and expert-routing baselines. Across the three benchmarks, IERA improves Acc-2 and F1 by 0.59 and 0.75 percentage points on average over the strongest reported baselines and reducing MAE by 6.5\% on CMU-MOSI and 4.4\% on CMU-MOSEI. Ablations confirm each stage's contribution and the benefit of language anchoring with selective nonverbal routing, advancing context-sensitive affective computing by treating nonverbal cues as context-dependent evidence rather than static fusion features.

	\end{abstract}
	

	\section{Introduction}
	\label{sec:introduction}
	
	Smiles, gaze shifts, pauses, and prosodic rises are observable, yet their affective meanings are not fixed. The same behavior can express agreement, politeness, disbelief, discomfort, or sarcasm depending on how it unfolds and what is being said. This ambiguity distinguishes social-affective understanding from static object or action recognition: the relevant signal is not merely the occurrence of a behavior, but its temporal formation and discourse-dependent function. Multimodal sentiment analysis (MSA) provides a concrete task for studying this problem by estimating utterance-level sentiment from language, acoustic, and visual streams \cite{das2023multimodal,singh2024survey,yang2025large}. In this setting, the modalities play complementary but asymmetric roles. Language typically supplies the propositional semantic reference of an utterance, while prosody and facial behavior qualify, intensify, attenuate, contradict, or revise that reference. Thus, nonverbal cues become sentiment-relevant only after two conditions are resolved: the temporal support over which they are formed and the linguistic context under which they are interpreted. A central challenge, therefore, is not merely how to fuse multimodal representations, but how observable nonverbal behavior becomes sentiment-relevant contextual evidence. 

	Existing MSA methods have made substantial progress in representation learning and fusion. Tensor and low-rank methods model higher-order interactions \cite{zadeh-etal-2017-tensor,liu-etal-2018-lowrank}; cross-modal Transformers capture directional dependencies in unaligned sequences \cite{tsai-etal-2019-multimodal}. Recent studies extend these directions through multi-level contrastive alignment and hierarchical fusion \cite{zhuang2025mlcl,wen2025dashfusion}. Text-centric models inject or align nonverbal information with pretrained language representations \cite{mai2025injecting,zhang2026tbmen}. Dynamic fusion and mixture-of-experts (MoE) models further adapt modality, interaction, or expert contributions to each sample \cite{tsai-etal-2020-multimodal,feng-etal-2024-knowledge, gao2024euar,yu-etal-2024-mmoe}. 	These approaches increasingly produce strong multimodal representations. However, most existing formulations optimize representation alignment, cross-modal interaction, or adaptive fusion as the primary objective. While cross-modal attention can learn contextual dependencies and dynamic routers can reweight modality-specific features, they do not explicitly separate the formation of temporally supported nonverbal states from their language-conditioned interpretation before routing. Consequently, routing decisions may be made over features whose temporal scope or semantic role has not been explicitly resolved.
	
	In this paper, we propose Interactive Evidence Resolution Architecture (\methodname{}), comprising three modules. Adaptive Temporal Support Encoding (ATSE) forms local-level, segment-level, and utterance-level candidate states for each acoustic and visual frame and dynamically allocates their temporal support. Language-Conditioned Selective Evolution (\lcse{}) then uses textual context to modulate the selective input and update gates of selective state-space model (SSM) evolution, yielding two interpreted interaction sequences: text-conditioned acoustic evidence \(\mathbf{E}^{A\mid T}\), and text-conditioned visual evidence \(\mathbf{E}^{V\mid T}\). Here \(T\), \(A\), and \(V\) denote the textual, acoustic, and visual streams, respectively.  Finally, a language-anchored routing (\lair{}) retains the textual representation as an semantic reference and routes only the complementary contributions of \(\mathbf{E}^{A\mid T}\) and \(\mathbf{E}^{V\mid T}\). The router allocates weights over interpreted text-conditioned interactions rather than raw modality streams, and updates the language-anchored sentiment representation through selectively routed nonverbal evidence.
	
	Our contributions are summarized as follows:
	\begin{itemize}

		\item We propose \methodname{}, a sequential evidence-resolution architecture that separates support formation, contextual interpretation, and interaction allocation while preserving their computational order.
		
		\item We design three corresponding modules: \atse{} adaptively selects local-, segment-, and utterance-level support for nonverbal states; \lcse{} makes acoustic and visual evolution explicitly conditioned on textual context; and \lair{} keeps language as an always-active anchor while routing the complementary \(\mathbf{E}^{A\mid T}\) and \(\mathbf{E}^{V\mid T}\) interactions.
		
		\item We conduct experiments on CMU-MOSI and CMU-MOSEI. IERA consistently outperforms strong fusion, state-space, and routing-based baselines, and component-matched ablations validate the contribution of each stage and the benefit of language anchoring with selective nonverbal routing.
	\end{itemize}
	
	\section{Related Work}
	\label{sec:related-work}
	
	\subsection{Multimodal Sentiment Analysis}
	
	MSA has developed along two closely related lines: learning informative modality representations and modeling their cross-modal interactions. However, most existing methods treat fusion as a single-step operation, in which temporal evidence formation, contextual interpretation, and interaction allocation are either entangled or implicitly assumed to be resolved. Early fusion methods captured uni-, bi-, and tri-modal dynamics through tensor products, with low-rank factorization later reducing the cost of high-order fusion \cite{zadeh-etal-2017-tensor,liu-etal-2018-lowrank}. Factorized representation learning separated joint discriminative information from modality-specific generative factors \cite{tsai2019factorized}; MISA decomposed representations into invariant and specific subspaces \cite{hazarika2020misa}; and Self-MM generated unimodal supervision to improve modality-specific learning \cite{yu2021selfmm}. Recent methods coordinate uni-, bi-, and tri-modal consistency through multi-level contrastive learning \cite{zhuang2025mlcl}, or combine temporal and semantic alignment with hierarchical bottleneck fusion \cite{wen2025dashfusion}. Denoising bottleneck fusion filters redundant video evidence while retaining informative multimodal content \cite{wu-etal-2023-denoising}.
	
	Fusion architectures increasingly model asymmetric interactions. MulT uses directional cross-modal attention over unaligned sequences~\cite{tsai-etal-2019-multimodal}, while Words Can Shift and MAG inject nonverbal behavior into contextual or pretrained language representations \cite{wang2019words,rahman-etal-2020-integrating}. TETFN learns text-oriented pairwise mappings \cite{wang2023tetfn}, and ALMT progressively constructs a language-guided hyper-modality to suppress irrelevant nonverbal signals \cite{zhang-etal-2023-learning-language}. More recent text-centric models gate the injection of nonverbal information into a pretrained language model \cite{mai2025injecting}, or enhance text and nonverbal streams bidirectionally while retaining text as the semantic center \cite{zhang2026tbmen}. These studies establish the importance of representation decomposition, directional interaction, and language guidance. Yet they typically adapt either the representation or the fusion operator, leaving unresolved how nonverbal behavior becomes evidence that is ready to influence a sentiment judgment. In contrast, IERA enforces an ordered dependency from temporal-support formation to language-conditioned interpretation to interaction-level allocation, with language as an always-active semantic anchor.
	
	\subsection{Dynamic Multimodal Fusion and Mixture of Experts}
	
	Dynamic fusion and mixture-of-experts methods select computation or experts according to the input. Mixture-of-experts models learn a gating function that composes specialized predictors \cite{jacobs1991adaptive}. This principle has evolved from competitive local experts to large expert banks. Shared-plus-routed architectures retain always-active experts for common knowledge while routing remaining capacity toward specialized patterns~\cite{dai-etal-2024-deepseekmoe}. While such architectures are typically designed to achieve computational sparsity in large-scale models, we adopt the shared-plus-routed organization for a different purpose. In our framework, language itself serves as the always-active expert that supplies shared semantic evidence, and a dense, sample-wise two-way gate composes only the complementary interaction experts \(\mathbf{E}^{A\mid T}\) and \(\mathbf{E}^{V\mid T}\), rather than competing experts for computational gains.
	
	In multimodal learning, dynamic methods differ primarily in the unit they select. Multimodal Routing assigns sample-specific weights to unimodal and cross-modal factors \cite{tsai-etal-2020-multimodal}; KuDA identifies a sentiment-informed dominant modality and revises the remaining streams accordingly \cite{feng-etal-2024-knowledge}. ATSFN uses learned tokens to
	extract compact informative sequences before adaptive fusion~\cite{li2024atsfn}, whereas FRSR retrieves top-ranked temporal cues before IERArchical sentiment reasoning \cite{zhu-etal-2026-fast}. Multiscale and multi-level decision learning instead collects multimodal representations across network depths and adaptively combines their predictions~\cite{li2026multiscale}. At the expert level, EUAR uses predictive uncertainty to guide routing \cite{gao2024euar}, and MMoE specializes experts for different categories of multimodal interaction \cite{yu-etal-2024-mmoe}. PAMoE-MSA organizes experts around polarity-specific and polarity-common patterns~\cite{huang2025pamoe}, while MMoLRE separates shared and task-specific
	low-rank experts for joint sentiment and emotion learning~\cite{zhang2025mmolre}. EMOE treats modality pathways as dynamic experts and preserves their unimodal specialization \cite{fang2025emoe}. These works specialize over modalities, uncertainty, interaction categories, polarities, or tasks. They generally route raw modalities or uninterpreted interactions, and language is often treated as one modality among others. In contrast, \methodname{} keeps language as an always-active semantic expert and routes only the interpreted \(\mathbf{E}^{A\mid T}\) and \(\mathbf{E}^{V\mid T}\) specialists, after position-wise temporal-support selection and language-conditioned state evolution. Its MoE layer thus resolves \emph{which} complementary interaction is useful only after the model has established \emph{when} and \emph{how} that evidence should contribute.
	
	\subsection{State Space Model and Mamba}
	
	Structured SSM established an efficient alternative to attention for long-sequence modeling \cite{gu2022s4}. Mamba made the discretization, input, and readout parameters input dependent, allowing the recurrent dynamics to selectively propagate information in linear time \cite{gu2023mamba}. Mamba-2 subsequently connected selective SSM with attention-like transformations through structured state-space duality \cite{dao2024transformers}. Bidirectional variants have proved effective for noncausal visual sequences \cite{zhu2024visionmamba}. This motivates their use for visual evidence encoding, while acoustic evidence encoding can adopt causal or bidirectional variants depending on the temporal support. Recent multimodal Mamba models explore various interaction forms. Coupled Mamba introduces cross-chain state transitions so that each modality evolves with neighboring modality states \cite{li2024coupled}. MSAmba combines bidirectional intra-modal Mamba with a hybrid Mamba--attention module for centralized interaction \cite{he2025msamba}. AlignMamba performs local and global cross-modal alignment before Mamba fusion \cite{Li_2025_CVPR}. AlignMamba-2 moves alignment into dual optimal-transport and maximum-mean-discrepancy regularization during training, and combines modality-specific and shared experts within a modality-aware Mamba fusion layer \cite{li2026alignmamba2}. TF-Mamba couples text-aware enhancement, shared text/non-text dynamics, and text-guided queries to address missing modalities \cite{li-etal-2025-tf}.
	
	These models demonstrate the value of Mamba for multimodal encoding and fusion, but they typically employ it as a fusion encoder rather than as a mechanism for ordered evidence resolution, leaving temporal-support formation, text-conditioned interpretation, and interaction allocation unordered. \methodname{} uses selective recurrence to establish this ordering: textual context first transforms each nonverbal input, which then induces its input-selective state evolution. Importantly, embedding this conditional evolution between temporal-support formation and interaction routing preserves the natural sequential dependency of evidence resolution: temporal support determines what state is interpreted, and interpretation determines what evidence is routed.
	
		\begin{figure*}[t!]
		\centering
		\includegraphics[width=\linewidth]{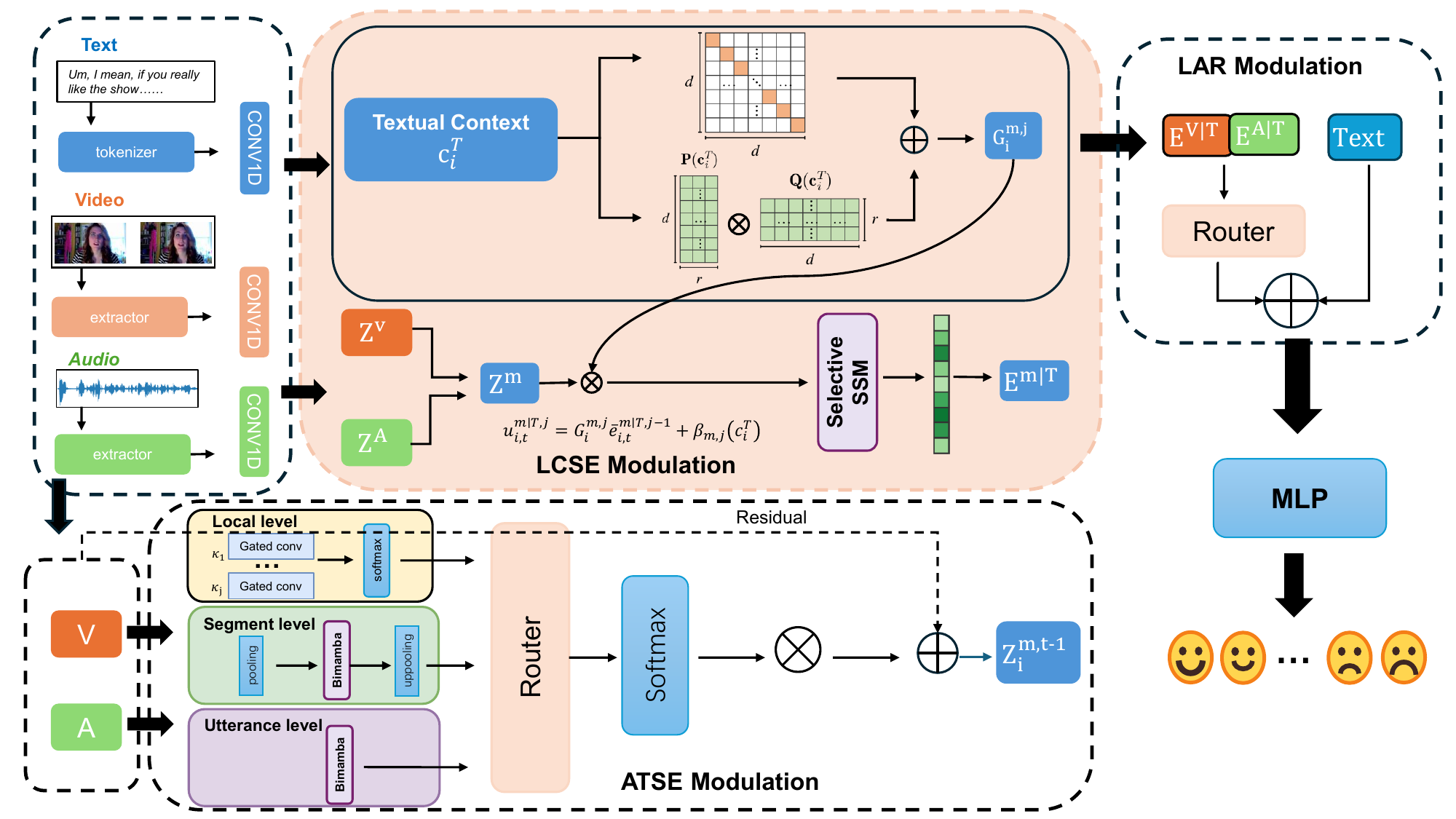}
		\caption{Architecture of \methodname{}.}
		\label{fig:hitier-architecture}
	\end{figure*}
	
	\section{Methodology}
	\label{sec:method}
	
	\subsection{Problem Formulation and Overview}
	\label{sec:problem-formulation}
	
	For the \(i\)-th utterance, let
	\(
	\mathcal{X}_i=\{\mathbf{X}_i^T,\mathbf{X}_i^A,\mathbf{X}_i^V\}
	\)
	denote textual, acoustic, and visual sequences, where
	\(\mathbf{X}_i^m\in\mathbb{R}^{L_i^m\times d_m}\) and the sequence lengths
	need not match. The goal is to estimate a continuous sentiment score
	\(y_i\in\mathbb{R}\). A pretrained language Transformer and modality-specific
	projections produce
	\begin{equation}
		\mathbf{Z}_i^T=\mathcal{E}_T(\mathbf{X}_i^T),
		\qquad
		\mathbf{Z}_i^{m,0}=\mathcal{P}_m(\mathbf{X}_i^m),
		\quad m\in\{A,V\},
	\end{equation}
	in a common width \(d\). Padding masks and variable-length batching are omitted
	from the notation. Here \(\mathcal{E}_T\) is the pretrained textual encoder.
	For each nonverbal modality \(m\), \(\mathcal{P}_m:
	\mathbb{R}^{L_i^m\times d_m}\!\to\!\mathbb{R}^{L_i^m\times d}\) is a learned,
	modality-specific projection that maps raw features to the common width while
	preserving that modality's temporal indexing; it does not align timestamps
	across modalities. Lowercase per-position feature and state vectors are treated
	as column vectors throughout.
	
	\methodname{} transforms context-dependent nonverbal cues into
	sentiment-relevant evidence through three stages, as shown in Fig.~\ref{fig:hitier-architecture}. First, \atse{} forms
	every acoustic and visual state over an input-dependent temporal support.
	Second, \lcse{} interprets each resulting nonverbal state by conditioning its
	selective evolution on textual context, producing the directed interaction
	sequences \(A\mid T\) and \(V\mid T\). The symbols \(T\), \(A\), and \(V\)
	denote the textual, acoustic, and visual streams; \(m\mid T\) denotes a directed
	interaction in which nonverbal stream \(m\) is conditioned on text. Third, a
	language-anchored router keeps
	the textual representation active as the semantic reference and allocates the
	complementary contribution of the two interpreted interactions. The stages form
	a sequential computational hierarchy: the output of each stage is the evidence
	presented to the next.
	
	\subsection{Selective State-Space Preliminaries}
	\label{sec:ssm-preliminaries}
	
	We first define the sequence operator shared by the two proposed mechanisms.
	For an input \(\mathbf{u}_t\in\mathbb{R}^{d}\), a selective SSM predicts
	input-dependent step sizes, input maps, and readout maps:
	\begin{equation}
		(\boldsymbol{\Delta}_t,\mathbf{B}_t,\mathbf{C}_t)
		= \Phi_{\theta}(\mathbf{u}_t),
		\label{eq:ssm-select}
	\end{equation}
	where \(\boldsymbol{\Delta}_t\in\mathbb{R}_{+}^{d}\) and
	\(\mathbf{B}_t,\mathbf{C}_t\in\mathbb{R}^{N}\) for state dimension \(N\).
	Following Mamba's channel-wise selective recurrence, channel \(k\) maintains
	\(\mathbf{h}_{t,k}\in\mathbb{R}^{N}\):
	\begin{equation}
		\begin{aligned}
			(\overline{\mathbf{A}}_{t,k},\overline{\mathbf{b}}_{t,k})
			&= \operatorname{Disc}
			(\mathbf{A}_{k},\mathbf{B}_t,\Delta_{t,k}), \\
			\mathbf{h}_{t,k}
			&= \overline{\mathbf{A}}_{t,k}\mathbf{h}_{t-1,k}
			+\overline{\mathbf{b}}_{t,k}u_{t,k}, \\
			o_{t,k}
			&= \mathbf{C}_t^{\top}\mathbf{h}_{t,k}+D_k u_{t,k},
			\qquad k=1,\ldots,d,
		\end{aligned}
		\label{eq:ssm-recurrence}
	\end{equation}
	where \(\mathbf{A}_{k}\in\mathbb{R}^{N\times N}\) is learned and
	\(\operatorname{Disc}\) denotes zero-order-hold discretization.
	Equations~\eqref{eq:ssm-select}--\eqref{eq:ssm-recurrence} define the sequence
	map \(\mathcal{S}_{\theta}(\mathbf{U})\). Following the abstraction used by
	modern SSM formulations, subsequent sections expose
	only the parameters or transformations introduced by our method rather than
	repeating the internal Mamba block.
	
	For noncausal acoustic and visual encoding, we use a bidirectional operator
	\begin{equation}
		\mathcal{B}_{\theta}(\mathbf{U})
		= \mathbf{W}_{b}
		\left[
		\mathcal{S}_{\theta_{\rightarrow}}(\mathbf{U})
		\,\Vert\,
		\operatorname{Rev}\!\left(
		\mathcal{S}_{\theta_{\leftarrow}}
		(\operatorname{Rev}(\mathbf{U}))
		\right)
		\right],
		\label{eq:bissm}
	\end{equation}
	where \(\Vert\) denotes concatenation and reversal is restricted to valid
	positions.
	
	\subsection{Temporal Evidence Formation}
	\label{sec:atse}
	
	Nonverbal events require different temporal extents before they can be treated
	as coherent cues. \atse{} therefore selects support rather than salient
	timestamps. At layer \(\ell\) of modality \(m\in\{A,V\}\), it constructs three
	candidate states from the
	normalized input \(\overline{\mathbf{Z}}_i^{m,\ell-1}\). The local candidate is
	a learned mixture of gated convolutions with odd kernels
	\(\mathcal{K}\):
	\begin{equation}
		\begin{aligned}
			\mathcal{G}_{k}^{m,\ell}(\mathbf{U})
			&= \tanh\!\left(\mathcal{C}_{k,v}^{m,\ell}(\mathbf{U})\right)
			\odot
			\sigma\!\left(\mathcal{C}_{k,g}^{m,\ell}(\mathbf{U})\right), \\
			\mathbf{R}_{i,\mathrm{loc}}^{m,\ell}
			&= \sum_{k\in\mathcal{K}}\pi_k^{m,\ell}
			\mathcal{G}_{k}^{m,\ell}
			(\overline{\mathbf{Z}}_i^{m,\ell-1}),
		\end{aligned}
		\label{eq:atse-local}
	\end{equation}
	where \(\boldsymbol{\pi}^{m,\ell}\) is a learned mixture-weight vector on the
	probability simplex over kernel sizes. The kernel mixture is shared across
	samples; input adaptivity is introduced by the temporal-support allocation
	below.
	
	Based on Eq.~\eqref{eq:bissm}, we construct segment-level and
	utterance-level evidence using mask-normalized, nonoverlapping pooling
	\(\mathcal{P}_s\) with stride \(s\), together with \(\mathcal{U}_s\), which
	restores segment states to their original windows:
	\begin{equation}
		\begin{aligned}
			\mathbf{R}_{i,\mathrm{seg}}^{m,\ell}
			&= \mathcal{U}_s\!\left[
			\mathcal{B}_{\theta_{m,\ell}}
			\bigl(\mathcal{P}_s
			(\overline{\mathbf{Z}}_i^{m,\ell-1})
			+\mathbf{e}_{\mathrm{seg}}^{m,\ell}\bigr)
			\right], \\
			\mathbf{R}_{i,\mathrm{utt}}^{m,\ell}
			&= \mathcal{B}_{\theta_{m,\ell}}
			\bigl(\overline{\mathbf{Z}}_i^{m,\ell-1}
			+\mathbf{e}_{\mathrm{utt}}^{m,\ell}\bigr),
		\end{aligned}
		\label{eq:atse-ssm-branches}
	\end{equation}
	where
	\(\mathbf{e}_{\mathrm{seg}}^{m,\ell},
	\mathbf{e}_{\mathrm{utt}}^{m,\ell}\in\mathbb{R}^{d}\)
	are learned support embeddings broadcast over the temporal positions of their
	respective branches. They identify segment-level and utterance-level inputs to
	the shared sequence operator. The same bidirectional SSM
	\(\mathcal{B}_{\theta_{m,\ell}}\) is used in both
	rows of Eq.~\eqref{eq:atse-ssm-branches}. Thus, the two candidates differ in
	temporal resolution rather than state-space parameter count.
	
	For support set
	\(\mathcal{R}=\{\mathrm{loc},\mathrm{seg},\mathrm{utt}\}\), a scalar scorer
	shared across the three candidates within a modality layer yields
	\begin{equation}
		\alpha_{i,t,r}^{m,\ell}
		= \frac{
			\exp\!\left(
			g_{m,\ell}(\mathbf{r}_{i,t,r}^{m,\ell})/\tau_s
			\right)
		}{
			\sum_{q\in\mathcal{R}}
			\exp\!\left(
			g_{m,\ell}(\mathbf{r}_{i,t,q}^{m,\ell})/\tau_s
			\right)
		},
		\label{eq:atse-routing}
	\end{equation}
	where \(\mathbf{r}_{i,t,r}^{m,\ell}\) is the candidate state at position \(t\)
	and \(\tau_s\) is a temperature. One scalar is shared by all channels at a
	position, so \(\boldsymbol{\alpha}_{i,t}^{m,\ell}\) represents a decision over
	temporal support rather than arbitrary feature rescaling. The layer update is
	\begin{equation}
		\mathbf{z}_{i,t}^{m,\ell}
		= \mathbf{z}_{i,t}^{m,\ell-1}
		+\rho_{m,\ell}\,
		\Psi_{m,\ell}\!\left(
		\sum_{r\in\mathcal{R}}
		\alpha_{i,t,r}^{m,\ell}
		\mathbf{r}_{i,t,r}^{m,\ell}
		\right),
		\label{eq:atse-update}
	\end{equation}
	where \(\Psi_{m,\ell}\) is a pointwise output transformation and
	\(\rho_{m,\ell}\) controls the residual update. The transformation
	\(\Psi_{m,\ell}\) incorporates normalization, activation, and dropout. The
	indices \(i\) and \(t\) make temporal-support allocation specific to each
	utterance and sequence position.
	
	\subsection{Contextual Evidence Interpretation}
	\label{sec:lcse}
	
	Temporal-support formation determines how a nonverbal state is represented but
	not what that state means. We therefore use the textual sequence to condition
	acoustic and visual state evolution. A textual conditioning context is first
	obtained as
	\begin{equation}
		\mathbf{c}_i^T=\operatorname{Ctx}_T(\mathbf{Z}_i^T),
		\label{eq:text-context}
	\end{equation}
	where \(\operatorname{Ctx}_T\) includes the normalization used before context
	aggregation and is distinct from the textual anchor readout used by the final
	router.
	Based on the output of the final \atse{} layer, the initial interaction state is
	\(\mathbf{E}_i^{m\mid T,0}=\mathbf{Z}_i^{m,L}\), with \(L\) denoting the
	number of \atse{} layers. At interaction layer \(j\), the text vector
	parameterizes the following sample-dependent linear map:
	\begin{equation}
		\begin{aligned}
			\mathbf{G}_i^{m,j}
			&= \operatorname{Diag}\!\left(
			\boldsymbol{\gamma}_{m,j}(\mathbf{c}_i^T)
			\right)
			+\eta_{m,j}\mathbf{L}_i^{m,j}, \\
			\mathbf{L}_i^{m,j}
			&= \mathbf{P}_{m,j}(\mathbf{c}_i^T)
			\mathbf{Q}_{m,j}(\mathbf{c}_i^T).
		\end{aligned}
		\label{eq:lcse-map}
	\end{equation}
	where
	\(\mathbf{P}_{m,j}(\mathbf{c}_i^T)\in\mathbb{R}^{d\times r}\),
	\(\mathbf{Q}_{m,j}(\mathbf{c}_i^T)\in\mathbb{R}^{r\times d}\), and \(r\ll d\).
	Their entries are produced by learned affine matrix generators:
	\begin{equation}
		\begin{aligned}
			\operatorname{vec}\!\left(\mathbf{P}_{m,j}(\mathbf{c}_i^T)\right)
			&= \mathbf{U}_{m,j}^{P}\mathbf{c}_i^T+\mathbf{b}_{m,j}^{P}, \\
			\operatorname{vec}\!\left(\mathbf{Q}_{m,j}(\mathbf{c}_i^T)\right)
			&= \mathbf{U}_{m,j}^{Q}\mathbf{c}_i^T+\mathbf{b}_{m,j}^{Q},
		\end{aligned}
		\label{eq:lcse-matrix-generators}
	\end{equation}
	where
	\(\mathbf{U}_{m,j}^{P},\mathbf{U}_{m,j}^{Q}\in
	\mathbb{R}^{dr\times d}\) and
	\(\mathbf{b}_{m,j}^{P},\mathbf{b}_{m,j}^{Q}\in\mathbb{R}^{dr}\).
	The diagonal
	term controls channel sensitivity, while the low-rank term permits
	text-dependent cross-channel interaction without generating an unrestricted
	\(d\times d\) matrix.
	
	The conditioned input at nonverbal position \(t\) is
	\begin{equation}
		\mathbf{u}_{i,t}^{m\mid T,j}
		= \mathbf{G}_i^{m,j}
		\overline{\mathbf{e}}_{i,t}^{m\mid T,j-1}
		+\boldsymbol{\beta}_{m,j}(\mathbf{c}_i^T),
		\label{eq:lcse-input}
	\end{equation}
	where \(\overline{\mathbf{e}}\) denotes a normalized target state. Importantly,
	text does not directly generate the SSM transition matrix. Instead,
	Eq.~\eqref{eq:lcse-input} changes the input to Mamba's selection function:
	\begin{equation}
		(\boldsymbol{\Delta}_{i,t}^{m,j},
		\mathbf{B}_{i,t}^{m,j},
		\mathbf{C}_{i,t}^{m,j})
		= \Phi_{m,j}(\mathbf{u}_{i,t}^{m\mid T,j}).
		\label{eq:lcse-selection}
	\end{equation}
	Language thus influences the input-dependent state dynamics through the
	conditioned nonverbal evidence. Applying the channel-wise operator defined in
	Eqs.~\eqref{eq:ssm-select}--\eqref{eq:ssm-recurrence} gives
	\begin{equation}
		\begin{aligned}
			\mathbf{O}_i^{m\mid T,j}
			&= \mathcal{S}_{\theta_{m,j}}
			(\mathbf{U}_i^{m\mid T,j}), \\
			\mathbf{E}_i^{m\mid T,j}
			&= \mathbf{E}_i^{m\mid T,j-1}
			+\mathbf{O}_i^{m\mid T,j}.
		\end{aligned}
		\label{eq:lcse-recurrence}
	\end{equation}
	The context \(\mathbf{c}_i^T\) is sample dependent, whereas
	\(\mathbf{u}_{i,t}^{m\mid T,j}\) and its induced selective parameters remain
	position dependent. LCSE therefore implements sample-conditioned,
	position-wise selective evolution.
	Separate parameters for \(m=A\) and \(m=V\) produce two semantically explicit
	forms of interpreted interaction evidence: text-conditioned acoustic evidence
	\(\mathbf{E}_i^{A\mid T}\) and text-conditioned visual evidence
	\(\mathbf{E}_i^{V\mid T}\).
	
	\subsection{Interaction Evidence Allocation}
	\label{sec:anchored-routing}
	
	The diagnostic value of acoustic and visual qualifiers varies across utterances,
	so a fixed average can overemphasize an uninformative interaction. At the same
	time, routing all three modalities could suppress the textual semantics that
	define the utterance-level reference. We therefore use an anchored router to
	adaptively allocate only the two complementary interactions while keeping text
	active. Before this allocation, the two
	variable-length interaction sequences are summarized through a learned
	multiresolution readout. This readout is a sequence-summarization operation, not
	an additional evidence-resolution stage. Let
	\(\mathcal{D}_0\) be the identity and \(\mathcal{D}_j\) denote progressively
	downsampled temporal views, whose pooled states and mixture weights are
	\begin{equation}
		\begin{aligned}
			\mathbf{p}_{i,j}^{m\mid T}
			&= \operatorname{Pool}
			(\mathcal{D}_{j}^{m}(\mathbf{E}_i^{m\mid T})), \\
			\boldsymbol{\delta}_{i}^{m}
			&= \operatorname{softmax}\!\left(
			h_m([\mathbf{p}_{i,0}^{m\mid T};\ldots;
			\mathbf{p}_{i,J-1}^{m\mid T}])
			\right), \\
			\mathbf{e}_i^{m\mid T}
			&= \psi_m\!\left(
			\sum_{j=0}^{J-1}\delta_{i,j}^{m}
			\mathbf{p}_{i,j}^{m\mid T}
			\right).
		\end{aligned}
		\label{eq:expert-readout}
	\end{equation}
	Different from the conditioning context \(\operatorname{Ctx}_T(\mathbf{Z}_i^T)\),
	the textual anchor \(\mathbf{e}_i^T=\operatorname{Pool}_T(\mathbf{Z}_i^T)\) is
	retained directly in the fused state as the semantic reference. The functions
	\(h_m\) and \(\psi_m\) are learned modality-specific scoring and output maps.
	
	The router observes the semantic anchor and both interpreted interactions to
	estimate their context-dependent utility, but assigns mixture weights only to
	the latter two:
	\begin{equation}
		\begin{aligned}
			\mathbf{r}_i
			&= [\mathbf{e}_i^T;
			\mathbf{e}_i^{A\mid T};
			\mathbf{e}_i^{V\mid T}], \\
			(w_i^A,w_i^V)
			&= \operatorname{softmax}\!\left(
			g_{\theta}(\mathbf{r}_i)/\tau_r
			\right),
			\qquad w_i^A+w_i^V=1.
		\end{aligned}
		\label{eq:expert-router}
	\end{equation}
	The fused representation and sentiment estimate are
	\begin{equation}
		\begin{aligned}
			\mathbf{f}_i
			&= \mathbf{e}_i^T
			+2\!\sum_{m\in\{A,V\}}w_i^m\mathbf{e}_i^{m\mid T}, \\
			\widehat{y}_i
			&= \operatorname{Reg}(\mathbf{f}_i).
		\end{aligned}
		\label{eq:anchored-fusion}
	\end{equation}
	The textual anchor remains active in every fused representation. The factor \(2\)
	preserves the total coefficient of interaction evidence relative to the static
	three-path sum, while the sample-conditioned router dynamically allocates that
	evidence between the acoustic--text and visual--text interactions. Thus, the
	router does not re-evaluate whether text should be present and does not select
	among raw modalities; it allocates which interpreted nonverbal interaction
	provides the more useful contextual refinement.
	
	\subsection{Training Objective}
	\label{sec:training-objective}
	
	The main task uses mean absolute error. As training regularization, we
	additionally supervise each unimodal encoder with a soft ordinal Gaussian
	objective. This auxiliary objective is not part of the three-stage evidence
	resolution used at inference. For ordered sentiment
	centers \(c\in\mathcal{C}\), define
	\begin{equation}
		\begin{aligned}
			a_{i,c}
			&= \operatorname{softmax}_{c}\!\left(
			-\frac{(y_i-c)^2}{2\tau_y^2}
			\right), \\
			\ell_{i,c}^{m}
			&= \frac{1}{2}\exp(-s_{i,c}^{m})
			(y_i-\mu_{i,c}^{m})^2
			+\frac{1}{2}s_{i,c}^{m}, \\
			\mathcal{L}_{\mathrm{ord}}^{m}
			&= \frac{1}{N}\sum_{i=1}^{N}
			\sum_{c\in\mathcal{C}}a_{i,c}\ell_{i,c}^{m}.
		\end{aligned}
		\label{eq:ordinal-auxiliary}
	\end{equation}
	Here \(\mu_{i,c}^{m}\) and \(s_{i,c}^{m}\) are a class-indexed mean and log
	variance predicted from modality \(m\). This construction defines a
	center-weighted heteroscedastic regression objective. The full loss is
	\begin{equation}
		\mathcal{L}
		= \frac{1}{N}\sum_{i=1}^{N}|y_i-\widehat{y}_i|
		+\frac{\lambda_{\mathrm{aux}}}{3}
		\sum_{m\in\{T,A,V\}}\mathcal{L}_{\mathrm{ord}}^{m}.
		\label{eq:training-objective}
	\end{equation}
	The auxiliary heads are used only during training as additional unimodal
	supervision.
	\section{Experiments}
	\label{sec:experiments}
	
	We evaluate \methodname{} through benchmark comparisons, matched component
	substitutions, and controlled comparisons of fusion designs.
	
	\subsection{Experimental Setup}
	\label{sec:experimental-setup}
	
	\subsubsection{Datasets and Metrics}
	
	We evaluate our proposed method on CMU-MOSI \cite{zadeh2016mosi} and CMU-MOSEI
	\cite{bagher-zadeh-etal-2018-multimodal} under unaligned conditions, and additionally on the official unaligned split of CH-SIMS
	\cite{yu-etal-2020-chsims}. For MOSI and MOSEI, we report binary accuracy
	(Acc-2) and weighted F1 after excluding exactly neutral instances, seven-class
	accuracy (Acc-7), and mean absolute error (MAE). 
	
	\subsubsection{Implementation Details}
	
	We use BERT-base as the language encoder across all benchmarks. Specifically,
	MOSI and MOSEI use bert-base-uncased, whereas CH-SIMS uses
	bert-base-chinese. The language encoder is fine-tuned jointly with the
	multimodal network. For CMU-MOSI and CMU-MOSEI, we use the pre-extracted
	COVAREP acoustic descriptors and Facet facial-expression descriptors released
	with each dataset \cite{zadeh2016mosi,bagher-zadeh-etal-2018-multimodal}. The
	acoustic feature dimension is \(d_A=5\) for CMU-MOSI and \(d_A=74\) for
	CMU-MOSEI; the visual feature dimension is \(d_V=20\) for CMU-MOSI and
	\(d_V=35\) for CMU-MOSEI.
	
	We project all three streams to width
	256. The selective state-space blocks use state dimension 16, convolution width
	4, expansion factor 2, and four layers; \lcse{} uses rank-8 conditional maps.
	We optimize the continuous sentiment objective with an \(L_1\) loss. Auxiliary
	ordinal heads are trained by the center-weighted heteroscedastic objective in
	Section~\ref{sec:method}. Their loss weights are 0.20 and 0.15 for
	CMU-MOSI and CMU-MOSEI, respectively. Optimization uses Adam with
	batch size 16. Under the unaligned setting, the learning-rate/weight-decay
	pairs are \(7\times10^{-5}/3\times10^{-3}\) for CMU-MOSI,
	\(5\times10^{-5}/1\times10^{-3}\) for CMU-MOSEI, following the dataset-specific
	defaults in the executable configuration. The learning rate is reduced by a
	factor of 0.5 when validation performance plateaus, and training stops after
	ten epochs without improvement.
	
	For every run, we select the checkpoint with the lowest validation \(L_1\)
	loss and report its performance on the held-out test set. The test set is not
	used for checkpoint selection.
	All compared variants within an ablation use the same feature pipeline, text
	backbone, checkpoint-selection rule, and training budget. Experiments are
	conducted on two NVIDIA GeForce RTX 4090 GPUs with TF32 disabled. At fusion, the
	sample-wise router observes the textual anchor
	\(\mathbf{\hat{E}}_i^T\) and the acoustic--text and visual--text expert
	representations \(\mathbf{\hat{E}}_i^{A\mid T}\) and \(\mathbf{\hat{E}}_i^{V\mid T}\).
	It assigns weights only to the two interaction experts, while the textual
	anchor remains always active.
	
	\subsection{Performance Comparison with the State-of-the-art Methods}
	\label{sec:overall-results}
	
	\begin{table*}[t]
		\centering
		\caption{Comparison with state-of-the-art methods on CMU-MOSI and
			CMU-MOSEI in terms of Acc-2 (\%), F1 (\%), Acc-7 (\%), and MAE. Baseline results are from the original papers. Acc-2
			and F1 exclude neutral instances. Best results are in bold. ``--'' indicates not reported in the original paper.}
		\label{tab:reported-mosi-mosei}
	\begin{tabular}{lcccc|cccc}
			\toprule
			& \multicolumn{4}{c|}{CMU-MOSI} & \multicolumn{4}{c}{CMU-MOSEI} \\
			Method & Acc-2 $\uparrow$ & F1 $\uparrow$ & Acc-7 $\uparrow$
			& MAE $\downarrow$ & Acc-2 $\uparrow$
			& F1 $\uparrow$ & Acc-7 $\uparrow$ & MAE $\downarrow$ \\
			\midrule
			LF-DNN~\cite{williams-etal-2018-recognizing} & 78.63 & 78.63 & 34.52 & 0.955
			& 82.74 & 82.52 & 50.83 & 0.580 \\
			MFM~\cite{tsai2019factorized} & -- & -- & 34.1 & 0.965
			& 82.86 & 82.85 & 51.34 & 0.573 \\
			LMF~\cite{liu-etal-2018-lowrank} & 82.5 & 82.4 & 33.2 & 0.917
			& 83.48 & 83.36 & 51.59 & 0.576 \\
			TFN~\cite{zadeh-etal-2017-tensor} & 80.8 & 80.7 & 34.9 & 0.901
			& 81.89 & 81.74 & 51.60 & 0.573 \\
			MulT~\cite{tsai-etal-2019-multimodal} & 83.0 & 82.8 & 40.0 & 0.871
			& 84.63 & 84.52 & 52.84 & 0.559 \\
			MISA~\cite{hazarika2020misa} & 83.4 & 83.6 & 42.3 & 0.783
			& 85.5 & 85.3 & 52.2 & 0.555 \\
			MAG-BERT~\cite{rahman-etal-2020-integrating} & 83.54 & 83.58 & 41.43 & 0.790
			& 84.82 & 84.71 & 50.41 & 0.583 \\
			Self-MM~\cite{yu2021selfmm} & 85.46 & 85.43 & 46.67 & 0.708
			& 85.15 & 84.90 & 53.87 & 0.531 \\
			HyCon~\cite{mai2023hycon} & 85.2 & 85.1 & 46.6 & 0.713
			& 85.4 & 85.6 & 52.8 & 0.601 \\
			UniMSE~\cite{hu-etal-2022-unimse} & 86.90 & 86.42 & 48.68 & 0.691
			& 87.50 & 87.46 & 54.39 & 0.523 \\
			ConFEDE~\cite{yang-etal-2023-confede} & 85.52 & 85.52 & 42.27 & 0.742
			& 85.82 & 85.83 & 54.86 & 0.522 \\
			DMD~\cite{li-etal-2023-dmd} & 86.0 & 86.0 & 45.6 & --
			& 86.6 & 86.6 & 54.6 & -- \\
			EUAR~\cite{gao2024euar} & 86.3 & 86.3 & 46.1 & --
			& 86.6 & 86.4 & 54.9 & -- \\
			EMOE~\cite{fang2025emoe} & 85.4 & 85.4 & 47.7 & 0.710
			& 85.3 & 85.3 & 54.1 & 0.536 \\
			ALMT~\cite{zhang-etal-2023-learning-language} & 86.43 & 86.47 & 49.42 & 0.683
			& 86.79 & 86.86 & 54.28 & 0.526 \\
			DBF~\cite{wu-etal-2023-denoising} & 86.9 & 86.9 & 44.8 & 0.693
			& 86.4 & 86.2 & 54.2 & 0.523 \\
			HyDiscGAN~\cite{wu-etal-2024-hydiscgan} & 86.7 & 86.3 & 43.2 & 0.749
			& 86.3 & 86.2 & 54.4 & 0.533 \\
			MCL-MCF~\cite{fan-etal-2025-mclmcf} & 87.3 & 87.2 & -- & 0.692
			& 86.4 & 86.3 & -- & 0.536 \\
			CLGSI~\cite{yang-etal-2024-clgsi} & 86.43 & 86.25 & 47.96 & 0.703
			& 86.32 & 86.18 & 54.56 & 0.532 \\
			MSAmba~\cite{he2025msamba} & 87.43 & 87.40 & 49.67 & 0.707
			& 86.86 & 86.93 & 54.21 & 0.507 \\
			AlignMamba-2~\cite{li2026alignmamba2} & 87.0 & 87.0 & -- & --
			& 86.5 & 86.5 & -- & -- \\
			\midrule
			\methodname{} & \textbf{87.96} & \textbf{87.95} & \textbf{49.85}
			& \textbf{0.6388} & \textbf{87.8} & \textbf{87.7}
			& \textbf{56.79} & \textbf{0.4849} \\
			\bottomrule
		\end{tabular}
	\end{table*}
	
\begin{table}[th!]
	\centering
	\caption{Performance comparison with state-of-the-art methods on CH-SIMS in terms of Acc-2 (\%), Acc-3 (\%), Acc-5 (\%), F1 (\%), MAE, and Corr. Baseline
		results are taken from the original papers. Best results are in bold. ``--'' indicates not reported in the original paper.}
	\label{tab:reported-chsims}
	\begin{tabular}{p{1.2cm}cccccc}
		\toprule
		Method & Acc-2 $\uparrow$ & Acc-3 $\uparrow$ & Acc-5 $\uparrow$
		& F1 $\uparrow$ & MAE $\downarrow$ & Corr $\uparrow$ \\
		\midrule
		TFN~\cite{zadeh-etal-2017-tensor} & 78.38 & 65.12 & 39.30 & 78.62 & 0.432 & 0.591 \\
		LMF~\cite{liu-etal-2018-lowrank} & 77.77 & 64.68 & 40.53 & 77.88 & 0.441 & 0.576 \\
		MFM~\cite{tsai2019factorized} & 75.06 & -- & -- & 75.58 & 0.477 & 0.525 \\
		MulT~\cite{tsai-etal-2019-multimodal} & 78.56 & 64.77 & 37.94 & 79.66 & 0.453 & 0.564 \\
		MISA~\cite{hazarika2020misa} & 76.54 & -- & -- & 76.59 & 0.447 & 0.563 \\
		MAG-BERT~\cite{rahman-etal-2020-integrating} & 74.44 & -- & -- & 71.75 & 0.492 & 0.399 \\
		Self-MM~\cite{yu2021selfmm} & 80.04 & 65.47 & 41.53 & 80.44 & 0.425 & 0.595 \\
		ALMT~\cite{zhang-etal-2023-learning-language} & 81.19 & 68.93 & 45.73 & 81.57 & 0.404 & 0.619 \\
		ConFEDE~\cite{yang-etal-2023-confede} & 81.05 & -- & 46.34 & 81.13 & \textbf{0.377} & 0.655 \\
		CLGSI~\cite{yang-etal-2024-clgsi} & 81.18 & -- & 45.95 & 80.59 & 0.408 & 0.634 \\
		MSAmba~\cite{he2025msamba} & 82.30 & 68.83 & 47.17
		& 81.75 & 0.403 & 0.646 \\
		\midrule
		\methodname{} & \textbf{83.25} & \textbf{70.24} & \textbf{47.7}
		& \textbf{83.21} & 0.3855 & \textbf{0.6619} \\
		\bottomrule
	\end{tabular}
\end{table}

	We compare \methodname{} with representative state-of-the-art MSA methods on CMU-MOSI, CMU-MOSEI and CH-SIMS. The comparative results are presented in Tables~\ref{tab:reported-mosi-mosei} and~\ref{tab:reported-chsims}. 
	
	\subsubsection{Performance Analysis on CMU-MOSI} \methodname{} achieves the best result in all four columns. The
	strongest Acc-2 and F1 baselines are MSAmba, which achieves 87.43\% and 87.40\%, respectively. 
	\methodname{} improves by 0.53 and 0.55 percentage points, respectively. The strongest Acc-7
	baseline is also MSAmba, which \methodname{} improves by 0.18 percentage points. For
	MAE, the strongest baseline is ALMT, which \methodname{} reduces to
	0.6388, a decrease of 0.0442. Although the Acc-7 gain on MOSI is modest, the
	simultaneous improvement in all four metrics, including a substantial MAE
	reduction, indicates that the model is not trading one aspect of performance for
	another.
	
	\subsubsection{Performance Analysis on CMU-MOSEI}  \methodname{} also achieves the best result on all four metrics. The strongest Acc-2 and F1 baselines are
	UniMSE, which achieves 87.50\% and 87.46\%, respectively. \methodname{} improves by 0.30 and 0.24 percentage points, respectively. EUAR attains the highest Acc-7 among the baselines at 54.90\%. \methodname{} improves by 1.89 percentage points. For MAE, the strongest baseline is MSAmba with an MAE of 0.507, which \methodname{} reduces to 0.4849, a decrease of 0.0221. The particularly large Acc-7 gain, nearly two percentage points over the best reported baseline, is important because Acc-7 measures fine-grained sentiment
	intensity rather than binary polarity. This is precisely where the
	evidence-resolution design is expected to help: nonverbal cues such as facial
	behavior and prosody often modulate the intensity of an utterance rather than
	flip its polarity, and resolving them into evidence through temporal-support
	formation, language-conditioned interpretation, and anchored routing allows the
	model to capture these intensity variations more accurately.
	
	\subsection{Ablation Studies}
	\label{sec:ablation}
	
	To analyze the contribution of each component, we conduct ablation experiments on CMU-MOSEI. We first ablate the two evidence-construction decisions namely the temporal support over which a nonverbal state is formed and the interpretation assigned to that state under textual context, in Section~\ref{sec:evidience-analysis}. Since LAIR operates on the outputs of the first two stages, we then analyze it separately in Section~\ref{sec:routing-analysis} as an evidence-allocation decision.
		
	\subsubsection{Evidence-Construction Analysis---ATSE and LCSE}
	\label{sec:evidience-analysis}
		
	\begin{table}[t!]
		\centering
		\caption{Evidence-construction component analysis on CMU-MOSEI under the unaligned condition, where CA means cross-attention mechanism.}
		\label{tab:component-ablation}
		\begin{tabular}{lcccc}
			\toprule
			Variant & Acc-2 $\uparrow$ & F1 $\uparrow$ & Acc-7 $\uparrow$ & MAE $\downarrow$ \\
			\midrule
			w/o \atse{} & 86.13 & 85.55 & 53.34 & 0.5327 \\
			\lcse{} replaced by CA & 87.11 & 86.98 & 54.17 & 0.5159 \\
			\methodname{} & \textbf{87.80} & \textbf{87.70} & \textbf{56.79} & \textbf{0.4849} \\
			\bottomrule
		\end{tabular}
	\end{table}
	
		\atse{} replaces adaptive temporal-support formation with modality-specific Transformer encoders. Replacing \lcse{} with cross-attention (CA) retains an interaction operator while removing language-conditioned selective evolution. Both variants use identical input features, hidden width, and training budget. Table~\ref{tab:component-ablation} reports the resulting controlled comparison. We draw three observations from this comparison. 
		
		First, removing \atse{} causes a larger degradation than replacing \lcse{} with cross-attention on every metric. Acc-2, F1, and Acc-7 drop by 1.67, 2.15, and 3.45 percentage points, respectively, and MAE increases by 0.0478. The degradation is especially pronounced on Acc-7, which measures fine-grained sentiment intensity rather than binary polarity. This pattern indicates that adaptive temporal-support formation is not a minor preprocessing choice but a necessary first stage. Without it, the model must form nonverbal states over a fixed receptive field, which cannot accommodate the different temporal extents over which smiles, pauses, or prosodic rises become coherent cues.
	
	Second, replacing \lcse{} with CA also degrades performance, but the reductions are smaller at 0.69, 0.72, and 2.62 percentage points in Acc-2, F1, and Acc-7, respectively, with a 0.0310 increase in MAE. This gap is informative. The CA still provides a strong text--nonverbal interaction operator, yet it lacks the selective, language-conditioned state evolution that \lcse{} introduces. The remaining gap therefore reflects the specific benefit of conditioning the evolution of each nonverbal state on textual context, rather than merely attending to text as an external source of information.
	
	Third, the two degradations are complementary. Removing \atse{} primarily damages the temporal support over which evidence is constructed; replacing \lcse{} primarily damages the contextual interpretation of that evidence. The full model IERA benefits from both stages operating in sequence. Taken together, the component analysis supports the claim that temporal-support formation and language-conditioned interpretation are both necessary, and that their contribution is best understood as an evidence-resolution process rather than a set of independent fusion modules.
	
\subsubsection{Evidence-Allocation Analysis---LAR}
\label{sec:routing-analysis}

The third stage of \methodname{} decides which interpreted interaction should refine the language anchor. To isolate this decision, we compare four fusion designs: (i) Equal weight summation, which combines the three streams with equal weights; (ii) No-router concatenation, which concatenates the textual anchor and the two interaction experts without dynamic allocation; (iii) A Three-expert router in which \(\mathbf{E}^T\), \(\mathbf{E}^{A\mid T}\), and \(\mathbf{E}^{V\mid T}\) compete for weight; and (iv) Our \lair{} module, in which text remains always active and only the two interpreted nonverbal interactions are routed. Table~\ref{tab:router-variants} reports the results.

\begin{table}[t!]
	\centering
	\caption{Performance comparison across fusion designs on CMU-MOSEI. Dynamic allocation is not used in either Equal weight summation or No-router concatenation. Best results are in bold.}
	\label{tab:router-variants}
	\begin{tabular}{lcccc}
		\toprule
		Fusion design & Acc-2 $\uparrow$ & F1 $\uparrow$ & Acc-7 $\uparrow$ & MAE $\downarrow$ \\
		\midrule
		Equal weight summation & 87.11 & 86.91 & 54.32 & 0.5204 \\
		No-router concatenation & 86.41 & 86.55 & 54.78 & 0.5062 \\
		Three-expert router & \textbf{87.42} & 87.26 & 53.38 & 0.5291 \\
		\lair{} & \textbf{87.80} & \textbf{87.70} & \textbf{56.79} & \textbf{0.4849} \\
		\bottomrule
	\end{tabular}
\end{table}

\lair{} module obtains the best result. Comparing with Equal weight summation, it improves Acc-2, F1, and Acc-7 by 0.69, 0.79, and 2.47 percentage points, respectively, and reduces MAE by 0.0355. Relative to no-router concatenation, the corresponding gains are 1.39, 1.15, and 2.01 percentage points, with a 0.0213 MAE reduction. These two comparisons make it unlikely that the improvement merely comes from adding interaction pathways or from a particular fusion scale: even when the same evidence is available, dynamic allocation over interpreted interactions is beneficial.

The most informative comparison is with the Three-expert router. It is 0.38 percentage points lower on Acc-2, which measures binary polarity, and 0.44 percentage points lower on F1 than \lair{}. It trails \lair{} by 3.41 percentage points on Acc-7 and by 0.0442 on MAE. Thus, letting text compete with the two interaction experts slightly affects coarse polarity decisions, but it is associated with substantially weaker fine-grained sentiment intensity and continuous regression. This pattern is consistent with the role of language in MSA: text typically supplies the propositional semantic reference of an utterance, and the nonverbal interactions act as qualifiers that refine that reference. A plausible interpretation is that competitive routing may down-weight the textual anchor, whereas keeping text always active assigns the router a narrower task: allocate the complementary correction supplied by \(\mathbf{E}^{A\mid T}\) and \(\mathbf{E}^{V\mid T}\), rather than re-evaluate whether language should be present. We note that the present comparison measures prediction performance rather than internal routing weights, so this interpretation remains a hypothesis rather than a directly verified mechanism. The result nonetheless supports the asymmetric design of \lair{} and, more broadly, the view that evidence allocation should operate on interpreted interactions rather than on raw modalities.

In summary, the fusion-design comparison shows that the benefit of \methodname{} does not come from simply adding more pathways or from a particular gating mechanism. It comes from preserving language as the semantic anchor while routing only the interpreted nonverbal interactions, which is exactly the third stage of the proposed evidence-resolution IERArchy.
	

	\section{Conclusion}
	\label{sec:conclusion}
	
This paper presented \methodname{} that resolves
context-dependent nonverbal cues into sentiment-relevant evidence. Rather than
fusing fixed modality representations, the framework
forms each nonverbal state over an adaptive temporal support, interprets that
state through language-conditioned selective evolution, and allocates the
resulting acoustic--language and visual--language interaction evidence.
Language remains active throughout as the semantic anchor, while the routed
interactions supply sample-dependent contextual refinement. 

Experiments across English and Chinese benchmarks under unaligned
conditions demonstrate consistent improvements over representative fusion,
state-space, and expert-routing methods. Controlled component and fusion
ablations support the complementary roles of the three stages without relying
on unverified claims about their learned routing distributions. These findings
show that effective multimodal sentiment modeling
depends not only on combining information from multiple modalities, but also on
resolving how observable behavior becomes contextual evidence for an affective
judgment.

\bibliographystyle{IEEEtran}
\bibliography{references}

\end{document}